# Task-Oriented Cross-Layer Adaptive Residual Enhancement for EEG Foundation Models

**Chenchao Yu[12†], Yanbo Meng[2†], Zhouyang Xu[23†], Yulong Liu[4], Yonghao Song[5], Ge Rong[26], Xuan Wen[1], Haojie Xiao[2], Sirui Han[4], Yike Guo[4]*, Xiaorong Gao[1]***

[1]School of Biomedical Engineering, Tsinghua University
[2]Beijing UniGrok Technology Co., Ltd.
[3]Department of Industrial Engineering, Tsinghua University
[4]Hong Kong University of Science and Technology
[5]Department of Computer Science and Technology, Tsinghua University
[6]Department of Precision Instrument, Tsinghua University
* Corresponding author: yikeguo@ust.hk, gxr-dea@tsinghua.edu.cn

## Abstract

Downstream adaptation of electroencephalography (EEG) foundation models typically relies on final-layer representations, whereas directly fusing hierarchical features may introduce redundant or task-irrelevant information. To address this limitation, this study proposes cross-layer adaptive residual enhancement (CLARE), which extracts candidate complementary information through cross-layer prediction and selectively integrates the predictive residuals through dynamic gating. Its task-oriented extension, TO-CLARE, adds auxiliary classification supervision to construct layer-specific task spaces, aligning residual extraction with the downstream classification objective. Both are evaluated on four EEG foundation models and three EEG decoding tasks under within-subject and cross-subject protocols. With EEG-JEPA frozen as the encoder, TO-CLARE achieves mean balanced accuracy (BA) of 57.33% and macro-averaged F1 score (Macro-F1) of 56.47% across the three datasets and two protocols, improving BA over Final-layer only, Concatenation, Sum, and Attention-based fusion by 3.73, 5.21, 1.70, and 5.09 percentage points, respectively, and exceeding CLARE by 1.79 and 1.61 percentage points in BA and Macro-F1. This comes at the cost of 446,773 additional parameters, about 9.1% of the frozen encoder. Ablations show that predictive residuals outperform full auxiliary-layer features in most settings and that additional auxiliary layers help within-subject performance. On the other three foundation models (CBraMod, LaBraM-Base, and REVE-Base), TO-CLARE improves over the final-layer baseline in 17 of 18 dataset-protocol settings, whereas simple concatenation remains stronger on FACED with CBraMod. These findings indicate that task-oriented cross-layer predictive residual learning is a promising way to improve the downstream use of hierarchical representations in EEG foundation models.

# 1 Introduction

Electroencephalography (EEG) is a non-invasive technique for recording brain activity. Owing to its high temporal resolution and relatively accessible data acquisition, EEG is widely used in brain–computer interfaces, neurological monitoring, computer-aided diagnosis, and the assessment of sleep, emotional, and cognitive states (Liu et al., 2025; Qin et al., 2023; Wu et al., 2022). However, EEG signals have low amplitudes, are susceptible to physiological artifacts and environmental noise, and are strongly non-stationary over time. Variations across subjects, recording sessions, acquisition configurations, and experimental paradigms further introduce distribution shifts, which compromise the transferability of models across subjects and application scenarios (Wu et al., 2022; Saha and Baumert, 2020; Wang et al., 2024). These challenges make it difficult for task-specific models trained on limited labeled data to learn robust and transferable representations, and they complicate generalization to unseen subjects and tasks (Lotte et al., 2018; Wu et al., 2022; Kostas et al., 2021).

Large-scale self-supervised pretraining offers a promising route to learning transferable EEG representations from unlabeled recordings and reduces the reliance on task-specific labeled data. BENDR (Kostas et al., 2021) uses contrastive self-supervised learning to obtain transferable sequence representations, and LaBraM (Jiang et al., 2024) learns cross-dataset representations through neural spectral tokenization and discrete neural code prediction. EEGPT (Wang et al., 2024) adopts spatiotemporal representation learning, CBraMod (Wang et al., 2025) introduces a criss-cross architecture for modeling temporal and spatial dependencies, and REVE (El Ouahidi et al., 2025) addresses heterogeneity in EEG acquisition configurations. More recently, EEG-JEPA (Li et al., 2026) replaces signal reconstruction with structured latent prediction in a joint-embedding predictive architecture. Together, these studies establish large-scale pretraining as a feasible basis for transferring EEG representations across diverse downstream decoding tasks.

However, transferable pretraining does not guarantee that the resulting representations suit every downstream task. A recent benchmark, EEG-FM-Compass (Liu et al., 2026), shows that linear probing with frozen encoders often performs worse than full-parameter fine-tuning, which highlights the importance of downstream adaptation strategies. In addition, representations at different encoder depths carry distinct task-dependent information. In language models, intermediate-layer representations may outperform final-layer representations on specific tasks (Skean et al., 2025), and in the EEG domain, DLink (Wang et al., 2026) shows that intermediate layers of EEG foundation models are useful for knowledge distillation. These findings indicate that intermediate-layer representations are task-dependent and complementary to the final-layer features. Nevertheless, existing adaptation strategies mainly focus on final-layer feature extraction or the optimization of pretrained parameters (Kostas et al., 2021; Wang et al., 2024; Liu et al., 2026), and the complementary value of intermediate-layer representations remains underexplored.

Hierarchical feature fusion is a straightforward way to exploit representations from different depths. Previous EEG studies integrate shallow and deep features (Hu et al., 2024), multi-view and multi-scale features (Yang, 2024; Tao et al., 2024), and discriminant features (Hazarika et al., 2018) to improve decoding performance. However, these fusion strategies have notable limitations. Concatenation increases the feature dimensionality and introduces additional projection parameters, which raises the risk of overfitting when labeled data are limited (Anuragi et al., 2024). Element-wise summation, as used in multi-scale EEG fusion (Yang, 2024), preserves the feature dimensionality but combines layers without learned layer-specific weights. Attention-based fusion (Hu et al., 2024; Huang et al., 2024) adaptively aggregates features through learned weights or inter-feature interactions. All of these approaches aggregate complete hierarchical representations, and none of them explicitly models the predictive relationship between the final layer and the intermediate layers. Therefore, the central issue is not to aggregate more hierarchical features, but to identify and selectively integrate the complementary information that intermediate layers contribute beyond the final-layer representation.

To address this issue, this study proposes a cross-layer adaptive residual enhancement (CLARE) framework and its task-oriented extension (TO-CLARE). CLARE establishes predictive mappings from the final-layer representation to selected intermediate-layer representations and takes the discrepancy between the observed and predicted representations as a candidate complementary residual. These residuals are injected into the final-layer representation through sample-wise dynamic gating instead of directly aggregating complete hierarchical features. Because residuals constructed in the original feature space may retain task-irrelevant information, TO-CLARE further introduces layer-specific task projectors under auxiliary classification supervision and moves cross-layer prediction and residual construction into task-supervised representation spaces. By imposing task supervision before residual extraction, TO-CLARE improves the task relevance of the residuals and the downstream use of hierarchical representations. The main contributions of this study are threefold:

**1. Cross-layer predictive residual adaptation.** A CLARE framework is proposed to reformulate hierarchical feature fusion as the extraction and dynamically gated injection of candidate complementary residuals, while preserving the direct propagation pathway of the final-layer representation.

**2. Task-oriented residual construction.** TO-CLARE is introduced to incorporate downstream classification supervision into layer-specific representation learning, which shifts cross-layer prediction and residual construction from general-purpose feature spaces to task-supervised latent spaces.

**3. Evaluation across EEG foundation models and decoding tasks.** Experiments on four EEG foundation models and three EEG decoding tasks

demonstrate the potential of predictive residual adaptation and reveal the benefits and limitations of task-oriented hierarchical fusion under within-subject and cross-subject evaluation protocols.

# 2 Related Work

## 2.1 Downstream Adaptation of EEG Foundation Models

Downstream adaptation of EEG foundation models has evolved from linear probing and full-parameter fine-tuning to parameter-efficient fine-tuning and task-specific adaptation. EEG-FM-Compass (Liu et al., 2026) and EEG-JEPA (Li et al., 2026) evaluate the transfer of pretrained representations with classifier-head training on frozen encoders and with full-parameter fine-tuning. To reduce the cost of fine-tuning, Lee et al. (2025) explore LoRA-based parameter-efficient adaptation. EEG-GraphAdapter (Suzumura et al., 2024) appends a graph adapter after the pretrained encoder to model electrode spatial relationships, while TASTEFUL (Jeon et al., 2025) and PEARL (Choi et al., 2026) achieve lightweight adaptation through task-relevant feature selection and prompt learning, respectively. TF-PEFT (W. Chen et al., 2026) uses dual time–frequency branches for feature adaptation, and SCOPE (Ma et al., 2026) and DEFT (Deng et al., 2026) improve adaptation to downstream tasks and to inter-subject variation through class-prototype guidance and task–subject disentanglement, respectively. These approaches improve adaptation through parameter-efficient optimization, task-specific feature learning, or subject-invariant representation learning. However, they do not address how intermediate-layer representations can be selectively integrated with final-layer features through cross-layer predictive relationships, which remains underexplored in the downstream adaptation of EEG foundation models.

## 2.2 Hierarchical Feature Fusion and Cross-Layer Knowledge Transfer

Representations from different layers of deep neural networks differ in abstraction and transferability (Yosinski et al., 2014). In EEG decoding, HASTF (Hu et al., 2024) integrates shallow- and deep-layer spatial features for emotion recognition, while the method of Yang (2024) and ADFCNN (Tao et al., 2024) exploit multi-view and multi-scale feature fusion for motor imagery decoding. Beyond feature fusion, FitNets (Romero et al., 2015) use intermediate-layer hints to transfer knowledge between teacher and student networks, DLink (Wang et al., 2026) distills knowledge from multiple layers of EEG foundation models into a student model, and EEG-JEPA (Li et al., 2026) introduces hierarchical latent prediction during pretraining. Although these studies support the utility of hierarchical representations, existing cross-layer mappings mainly serve feature alignment, knowledge transfer, or pretraining supervision. The downstream value of the discrepancy between an observed auxiliary representation and its cross-layer prediction remains unexplored.

### 2.3 Task-Oriented Representation Learning and Adaptive Residual Fusion

Deep supervision (Lee et al., 2015) adds auxiliary classification objectives at intermediate layers to improve the discriminative power of hidden representations, and FitNets (Romero et al., 2015) uses learnable mappings to align intermediate representations across networks. Residual networks (He et al., 2016) ease the optimization of deep networks by learning residual mappings with shortcut connections, and Highway Networks (Srivastava et al., 2015) and Squeeze-and-Excitation Networks (Hu et al., 2018) use learnable gates to regulate information flow and channel-wise feature responses, respectively. These mechanisms provide the methodological basis for supervised representation learning, residual modeling, and adaptive feature modulation. However, how to coordinate them to construct and selectively inject task-oriented cross-layer predictive residuals remains an open question in the downstream adaptation of EEG foundation models.

## 3 Method

The proposed approach consists of two progressively developed frameworks, CLARE and its task-oriented extension, TO-CLARE. CLARE establishes cross-layer predictive mappings directly in the pretrained feature space and constructs candidate complementary residuals by subtracting the predicted auxiliary-layer representations from their observed counterparts. TO-CLARE extends this formulation with independently supervised task projectors for the auxiliary layers, which moves cross-layer prediction and residual construction into task-supervised latent spaces. Both frameworks retain the final-layer representation as the main representation and inject residuals through sample-wise dynamic gating. The following sections describe TO-CLARE. CLARE corresponds to the same pipeline without the task projectors: cross-layer prediction and residual construction operate directly on the pretrained auxiliary-layer representations, and no auxiliary classification supervision is used. Formally, this corresponds to setting $Z_l := \mathrm{H}_{\mathrm{l}}$ and $\mathrm{d}_{\mathrm{t}} = \mathrm{D}$ in the following equations.

Figure 1 illustrates the overall architecture of TO-CLARE. Token representations from the final and selected intermediate layers of a pretrained EEG encoder serve as the main-layer and auxiliary-layer features, respectively. Layer-specific task projectors transform the auxiliary features into task-oriented representations, which are the prediction targets of independent cross-layer predictors that take the main-layer representation as input. The candidate complementary residuals are the differences between the observed task-oriented representations and their predictions. The residuals are projected into the main-layer feature space and adaptively injected into the main-layer representation through sample-wise dynamic gating. The fused representation is then used for downstream classification.

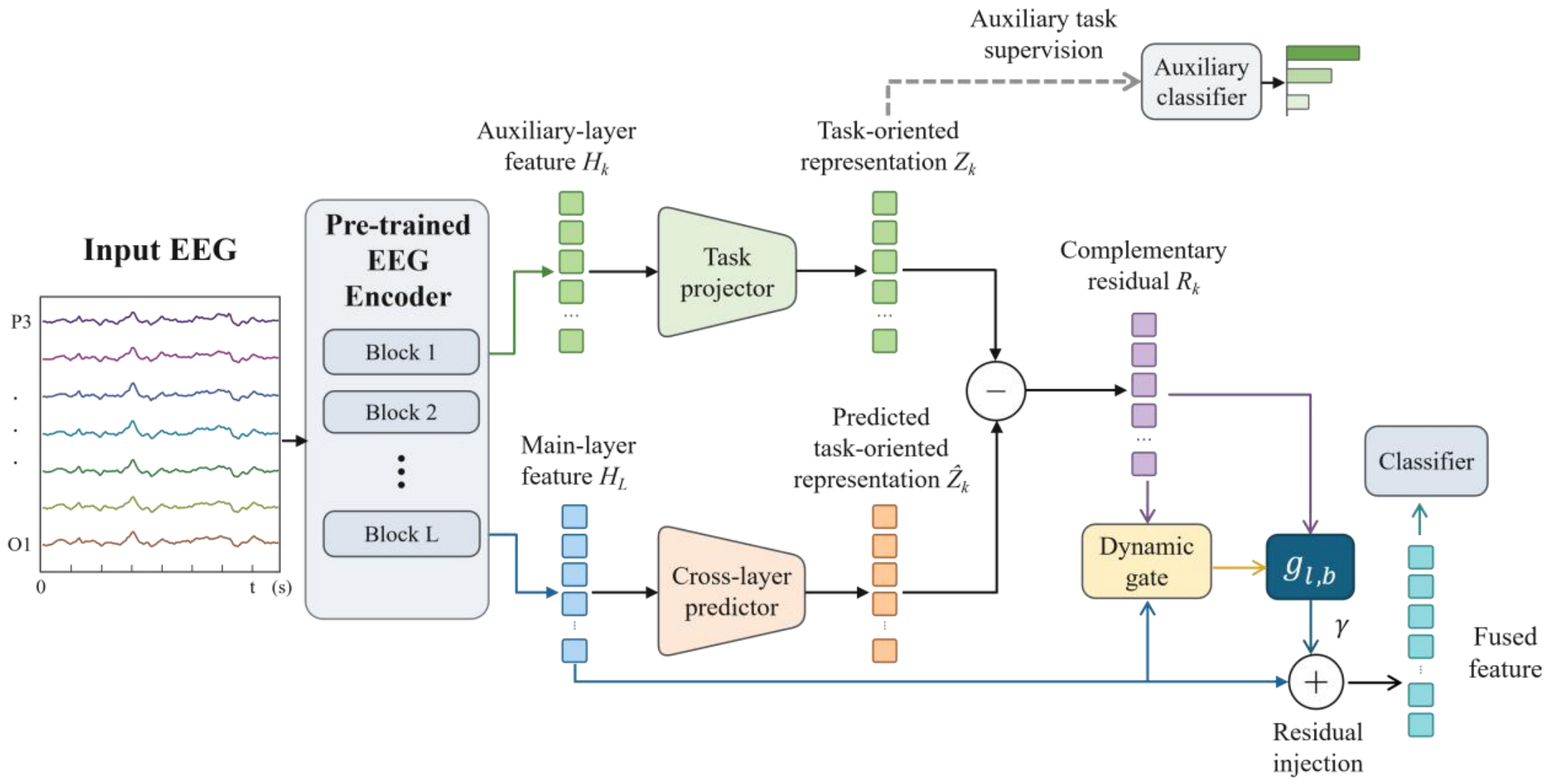

Figure 1: Overall architecture of TO-CLARE. Intermediate-layer representations are transformed into independently supervised task spaces and serve as the targets of cross-layer prediction from the main-layer representation. The resulting predictive residuals are projected into the main-layer feature space and adaptively integrated through sample-wise dynamic gating. The fused representation is then used for downstream classification. The auxiliary branch is illustrated for a single intermediate layer and can be instantiated independently for multiple layers.

## 3.1 Hierarchical Feature Extraction

Given an input batch of EEG samples $X$, latent representations at different network depths are first extracted through the input embedding module and the successive encoder layers of the pretrained model:

$$U_0 = \mathcal{E}(X) \tag{1}$$

$$U_l = F_l\left(U_{l-1}\right), \quad l = 1, \ldots, L \tag{2}$$

where $\mathcal{E}(\cdot)$ denotes the input embedding operation of the foundation model, $F_l(\cdot)$ denotes the feature transformation of the $l$-th encoder layer, $L$ is the encoder depth, and $U_l$ is the internal feature state of the $l$-th layer. The outputs of the selected layers are converted into a unified token sequence:

$$H_l = \rho_l\left(U_l\right) \in \mathbb{R}^{B \times N \times D} \tag{3}$$

where $B$, $N$, and $D$ denote the batch size, the number of tokens, and the feature dimension, respectively, and $\rho_l(\cdot)$ denotes the model-specific feature extraction operation. For EEG-JEPA, this operation consists of spatiotemporal flattening and independent layer-wise normalization. The representation of the final encoder layer serves as the main-layer representation, and selected intermediate-layer representations serve as auxiliary representations:

$$H_{\text{main}} = H_L, \; H_{\text{aux}} = \{H_l \mid l \in S\} \tag{4}$$

where $S \subseteq \{1, \ldots, L-1\}$ denotes the set of auxiliary layers involved in cross-layer adaptation. Hereafter, the final encoder layer is referred to as the main layer.

The feature extraction interface requires no modification of the pretrained encoder and does not depend on a specific pretraining objective. Its application, however, requires access to intermediate-layer representations with compatible token structures. In particular, the main-layer and auxiliary-layer representations must maintain corresponding token positions to support token-wise prediction, residual computation, and feature injection. Differences in feature dimensionality are accommodated through model-specific input and output projections. For architectures in which the token resolution or positional organization changes across encoder layers, additional token alignment is required before the framework is applied.

## 3.2 Layer-wise Task-Oriented Representation Learning

To align subsequent cross-layer prediction with the downstream task, TO-CLARE constructs an independent task projector for each auxiliary layer and learns layer-specific task latent spaces through auxiliary classification supervision. Hereafter, this supervision is referred to as task-space supervision, and the resulting layer-specific task latent spaces as task spaces. All auxiliary layers share the same downstream labels, while their task projectors and auxiliary classification heads remain independent.

**Layer-wise task projection.** For each auxiliary layer $l \in S$, an independent task projector $\mathcal{T}_l$ transforms pretrained features into task-oriented representations. Inspired by the lightweight feature adaptation of adapter modules (Houlsby et al., 2019), the projector consists of layer normalization followed by a two-layer multilayer perceptron (MLP) with GELU activation. For the $n$-th token of sample $b$, the projection is formulated as

$$\begin{aligned} Z_{l,b,n} &= \mathcal{T}_l\left(H_{l,b,n}\right) \\ &= Linear_{l,2}\left(GELU\left(Linear_{l,1}\left(LN_l\left(H_{l,b,n}\right)\right)\right)\right) \end{aligned} \tag{5}$$

where $\text{LN}_l$ denotes the layer normalization operation in the task projector of auxiliary layer $l$, and $\text{Linear}_{l,1}$ and $\text{Linear}_{l,2}$ perform linear transformations from $D$ to $d_h$ and from $d_h$ to $d_t$, respectively. The projection parameters are shared across token positions within each auxiliary layer and remain independent across layers.

**Auxiliary classification supervision.** An independent linear classification head is attached to each auxiliary layer, and the corresponding classifier $C_l$ produces class logits. Let $Z_{l,b} \in \mathbb{R}^{N \times d_t}$ denote the task representation of the $b$-th sample at auxiliary layer l, and $y_b$ its downstream class label. The auxiliary classification loss $\mathcal{L}_{\text{aux}}$ averages the cross-entropy over the samples in the batch and over the auxiliary layers:

$$\mathcal{L}_{\text{aux}} = \frac{1}{B|S|} \sum\nolimits_{l \in S} \sum\nolimits_{b=1}^{B} \text{CE}\left(C_l\left(MeanPool\left(Z_{l,b}\right)\right), y_b\right) \tag{6}$$

where MeanPool denotes mean pooling along the token dimension and CE(·) denotes the cross-entropy loss. This loss jointly optimizes the task projector and the auxiliary classification head of each layer, so that the mean-pooled, sample-level task representation carries class-discriminative information for the downstream task. Because supervision is applied at the sample level, individual tokens are not required to perform class discrimination independently. In addition, TO-CLARE uses the token-level task representations before pooling and classification as the targets of cross-layer prediction, rather than the class logits. This design introduces task supervision while preserving the original spatiotemporal token organization and the expressive capacity of the latent features. Consequently, the target of cross-layer prediction changes from the original general-purpose representation to a task-supervised latent representation, which allows the downstream task to shape the features before the candidate residuals are formed.

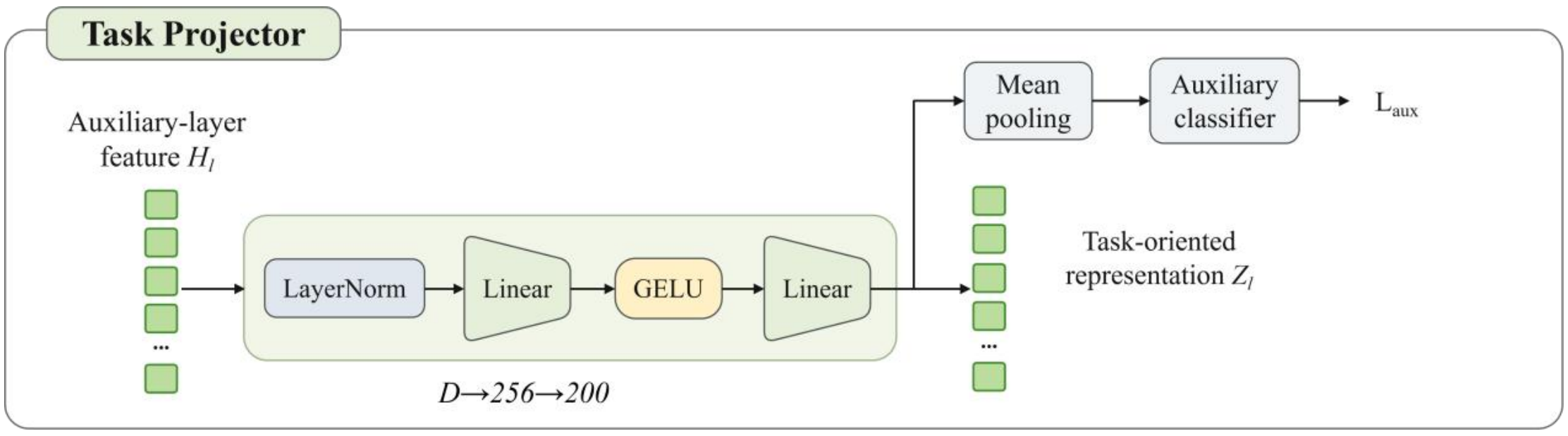

Figure 2: Layer-specific task projector. Auxiliary-layer tokens are transformed through layer normalization and a two-layer MLP with GELU activation. An auxiliary classification head provides sample-level supervision through the mean-pooled task representation, while the token-level representations are retained for subsequent cross-layer prediction.

## 3.3 Cross-Layer Predictive Residual Learning

**Cross-layer prediction of task representations.** For each auxiliary layer $l \in S$, an independent token-wise predictor $\mathcal{P}_l$ estimates the task representation of this layer from the main-layer features. Inspired by bottleneck adapters (Houlsby et al., 2019), the predictor consists of a two-layer MLP with a low-dimensional bottleneck, which constrains the mapping capacity and reduces the number of additional parameters. The predictor receives the main-layer representation with the stop-gradient operation applied. Let $h \in \mathbb{R}^D$ denote an individual main-layer token. The cross-layer prediction is defined as

$$\widehat{Z}_l = \mathcal{P}_l\left(sg\left(H_L\right)\right), \quad \widehat{Z}_l \in \mathbb{R}^{B \times N \times d_t},$$

$$\mathcal{P}_l(h) = Linear^{(l)}_{r \to d_t}\left(Dropout\left(GELU\left(Linear^{(l)}_{D \to r}(h)\right)\right)\right) \tag{7}$$

where $r$ and $d_t$ denote the bottleneck dimension of the predictor and the dimension of the task space, respectively. The two linear transformations map each token from $D$ to $r$ and from $r$ to $d_t$. The GELU activation provides nonlinear transformation, and dropout provides optional regularization, with dropout value 0.3. The same predictor is applied to all token positions within an auxiliary layer, which preserves token-level positional correspondence. The stop-gradient operation $\mathrm{sg}(\cdot)$ keeps the input values unchanged in the forward pass and blocks gradient propagation during backpropagation.

**Prediction target and loss.** The prediction target is the task representation $Z_l$ before pooling, which is obtained from the layer-wise task-oriented representation learning module. For each auxiliary layer $l$, the element-wise Smooth L1 loss is averaged over the batch, token, and task-feature dimensions and then over all auxiliary layers:

$$\mathcal{L}_{\mathrm{pred}} = \frac{1}{|\mathcal{S}|} \sum_{l \in \mathcal{S}} \mathrm{SmoothL1}_{\mathrm{mean}}\left(\widehat{Z}_l, \mathrm{sg}\left(Z_l\right)\right) \tag{8}$$

Equations (7) and (8) apply stop-gradient operations to the main-layer input and the auxiliary-layer target, respectively, which ensures that the prediction loss updates only the corresponding predictors.

**Task-space residual extraction.** For each auxiliary layer, the predicted representation at each token position is subtracted from the corresponding observed task representation, which yields a candidate complementary residual:

$$R_l = Z_l - sg\left(\widehat{Z}_l\right), \quad R_l \in \mathbb{R}^{B \times N \times d_t} \tag{9}$$

The predicted representation is detached during residual computation, which prevents the downstream classification loss from directly updating the cross-layer predictor through the residual branch. Together with the stop-gradient operations applied to the predictor input and prediction target, this design separates the optimization of the predictors from the classification objective. The observed task representation $Z_l$ remains differentiable, so classification gradients can reach the task projector through the residual branch when its parameters are trainable. Section 3.5 specifies which modules are updated in each training stage.

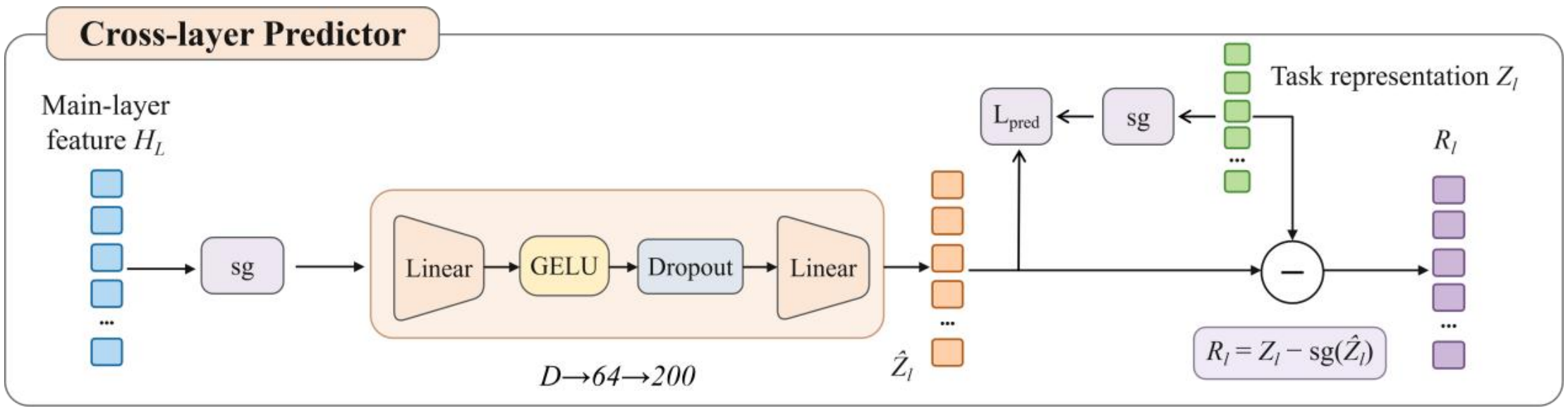

Figure 3: Cross-layer prediction and residual construction. A bottleneck predictor estimates the task-oriented representation of an auxiliary layer from the main-layer representation. Stop-gradient operations applied to the predictor input, the prediction target, and the predicted representation in the residual branch regulate gradient propagation between the prediction and classification objectives.

## 3.4 Dynamically Gated Residual Injection

**Layer-wise residual projection.** For each auxiliary layer $l \in S$, an independent linear projection layer maps the $d_t$-dimensional task residual into the $D$-dimensional main-layer feature space, which aligns the residual features with the main-layer representation space:

$$\widetilde{R}_l = Linear_l^{\mathrm{res}}(R_l),\ \widetilde{R}_l \in \mathbb{R}^{B \times N \times D} \tag{10}$$

where $\mathrm{Linear}_l^{\mathrm{res}}$ denotes a linear layer with bias whose parameters are shared across all token positions within the corresponding auxiliary layer. This projection preserves the number and order of tokens, which allows the projected residual $\tilde{R}_l$ to be injected into the main-layer features at the corresponding positions.

**Sample-wise dynamic gating.** For sample $b$ and auxiliary layer $l$, the injection weight is adaptively determined from the magnitudes of the main-layer representation and the corresponding residual. The mean of the main-layer features across tokens serves as a global descriptor for gate computation, and the mean absolute magnitude of the projected residual characterizes the degree of deviation contributed by the auxiliary branch across feature dimensions. The gating weight is defined as

$$\begin{gathered} u_b = MeanPool(H_{L,b}),\ v_{l,b} = MeanPool\left(\left|\widetilde{R}_{l,b}\right|\right), \\ g_{l,b} = \sigma\left(\frac{G_l\left(\mathcal{N}_l(u_b, v_{l,b})\right)}{\tau}\right) \end{gathered} \tag{11}$$

where $\mathcal{N}_l$ applies layer normalization to each of the two descriptor vectors and concatenates them (Section 4.1), $G_l$ denotes a two-layer MLP specific to auxiliary layer $l$, $\tau$ is a temperature parameter, and $\sigma$ denotes the sigmoid function. The resulting scalar weight $g_{l,b} \in (0,1)$ regulates the injection strength of the corresponding residual for sample $b$.

**Multi-layer residual fusion.** For sample $b$, the projected residual of each auxiliary layer is scaled by its gating weight, and the scaled residuals are summed across auxiliary layers. A shared learnable coefficient $\gamma$ further controls the overall injection strength. The weighted residuals are added to the main-layer representation through a direct residual connection:

$$H_b^* = H_{L,b} + \gamma \sum\nolimits_{l \in \mathcal{S}} \left( g_{l,b} \widetilde{R}_{l,b} \right), \; H_b^* \in \mathbb{R}^{N \times D} \tag{12}$$

The coefficient $\gamma$ is initialized to a small positive value (0.05) to limit the initial contribution of the residual branches, and its value is optimized under the downstream classification objective. Stacking the fused representations across the batch yields $\mathrm{H}^* \in \mathbb{R}^{\mathrm{B \times N \times D}}$, which is passed to the downstream classification module. This module aggregates the tokens and maps the aggregated representation to class logits:

$$s^* = C_f \left( \mathcal{A} \left( H^* \right) \right) \in \mathbb{R}^{B \times K} \tag{13}$$

where $\mathcal{A}$ denotes the token aggregation operation in the downstream classification module, $\mathrm{C_f}$ denotes the classification mapping applied after aggregation, and K denotes the number of classes in the downstream task.

The aggregation $\mathcal{A}$ uses gated additive attention pooling. For a token sequence $H^* \in \mathbb{R}^{B \times N \times D}$, where N is the number of channels multiplied by the number of patches, it first computes value = tanh(Linear(LN($H^*$))) and gate = sigmoid (Linear(LN($H^*$))), where LN denotes layer normalization, and multiplies them element-wise to obtain hidden = value $\odot$ gate. The result is passed through Linear(Dropout(hidden)) to produce a score for each token, and a masked softmax along the token dimension converts the scores into attention weights $\alpha_i$. The aggregated representation is the weighted sum $z = \sum_i \alpha_i H^*_i$. The classification mapping $C_f$ is a multilayer perceptron that applies layer normalization to the aggregated representation (200 dimensions), followed by a linear layer (200 → 128), an GELU activation, dropout with a rate of 0.1, and a final linear layer (128 → K).

## 3.5 Training Objective

TO-CLARE is trained in two stages. In the task-oriented representation learning stage, the auxiliary classification loss $\mathcal{L}_{\mathrm{aux}}$ in Eq. (6) jointly optimizes the task projector and auxiliary classification head of each auxiliary layer. In the main classification stage, the total loss combines the downstream classification loss, the cross-layer prediction loss, and the gate regularization term.

**Downstream classification loss.** Let $\mathrm{s_b^*}$ denote the classification logits of sample b obtained from Eq. (13), and $y_b$ the corresponding ground-truth label. The downstream classification loss is defined as

$$\mathcal{L}_{\text{cls}} = \frac{1}{B} \sum_{b=1}^{B} \text{CE}\left(s_b^*, y_b\right) \tag{14}$$

This objective supervises the residual projection layers, dynamic gating modules, global residual scaling coefficient, and downstream classifier. Although the observed task representation is not detached in Eq. (9), the task projectors are frozen in this stage, so the classification loss does not update them through the residual branch. If the task projectors were still updated in the main classification stage, the target of cross-layer prediction would change along with them (target drift); this does not occur under the current setting. When the encoder is unfrozen, the classification gradients further propagate to the encoder parameters.

**Gate regularization.** To regulate the average injection strength of each auxiliary layer, a gate regularization term penalizes the squared deviation between the batch-averaged gating weight and a predefined target value:

$$\mathcal{L}_{\text{gate}} = \frac{1}{|\mathcal{S}|} \sum_{l \in \mathcal{S}} \left( \frac{1}{B} \sum_{b=1}^{B} g_{l,b} - g_{\text{target}} \right)^2 \tag{15}$$

where $\mathcal{S}$ denotes the set of auxiliary layers, B is the batch size, and $\text{g}_{\text{target}}$ denotes the predefined target gating value. Rather than imposing a fixed injection weight on individual samples, the regularization term penalizes the deviation of the batch-averaged gating response from the target value.

**Overall training objective.** In the main classification stage, the total loss is formulated as:

$$\mathcal{L}_{\text{total}} = \mathcal{L}_{\text{cls}} + \lambda_{\text{pred}} \mathcal{L}_{\text{pred}} + \lambda_{\text{gate}} \mathcal{L}_{\text{gate}} \tag{16}$$

where $\lambda_{\text{pred}}$ and $\lambda_{\text{gate}}$ control the contributions of the cross-layer prediction loss and the gate regularization, respectively, and setting either coefficient to zero disables the corresponding term. Under the stop-gradient operations defined in Section 3.3, the prediction loss updates only the cross-layer predictors, whereas the classification loss supervises residual adaptation and downstream classification. The auxiliary classification objective in Eq. (6) is used only in the task-oriented representation learning stage and is not included in the main classification objective. The values of $\lambda_{\text{pred}}$, $\lambda_{\text{gate}}$, and $\text{g}_{\text{target}}$ are 0.1, 0.05 and 0.5.

# 4 Experiments

## 4.1 Experimental Settings

**Datasets and evaluation protocols.** Three publicly available EEG datasets are selected to evaluate the proposed methods across distinct decoding tasks: FACED (Chen et al., 2023) for emotion recognition, BCI Competition IV 2b (Leeb et al., 2007) for motor imagery, and EEGMat (Zyma et al., 2019) for cognitive state recognition. The datasets differ in acquisition configuration, experimental paradigm, and classification objective (Table 1).

Table 1: Downstream datasets and task configurations

| Dataset | Task | Classes | Participants | Channels | Task time window |
| --- | --- | --- | --- | --- | --- |
| FACED | Emotion recognition | 9 | 123 | 30 | 0–10 s |
| BCI-IV-2b | Motor imagery | 2 | 9 | 3 | −0.5–4.0 s |
| EEGMat | Cognitive state recognition | 2 | 36 | 19 | 0–4 s |

FACED comprises EEG recordings from 123 participants during the presentation of 28 emotion-eliciting video clips, covering nine emotional categories: anger, fear, disgust, sadness, pleasure, inspiration, joy, tenderness, and neutrality. BCI-IV-2b contains left- and right-hand motor imagery recordings from nine participants, with three bipolar EEG channels (C3, Cz, and C4) and concurrently recorded electrooculography (EOG) signals; only the EEG channels are used in this study. EEGMat contains recordings from 36 participants during mental arithmetic and resting-state conditions, and 19 EEG channels are used for binary classification of cognitive state.

The task-specific temporal windows, class definitions, and channel configurations follow the corresponding task specifications of EEG-Arena (Z. Chen et al., 2026). Specifically, EEG segments from 0 to 10 s after stimulus onset are used for FACED, segments from −0.5 to 4.0 s relative to cue onset are used for BCI-IV-2b, and 4-s segments are used for EEGMat. All EEG recordings are resampled to 200 Hz. Model-specific filtering, channel mapping, normalization, and temporal segmentation are then performed according to the input requirements of each pretrained foundation model.

Following the data partitioning procedures implemented in EEG-Arena (Z. Chen et al., 2026), two evaluation protocols are employed: within-subject (WS) and cross-subject (CS). Under the WS protocol, EEG samples are randomly shuffled and partitioned into five approximately equal folds. Under the CS protocol, participants are sorted by subject identifier and partitioned into five approximately equal folds, and all samples from each participant are assigned exclusively to the same fold. In both protocols, three folds are used for training, one for validation, and one for testing. Each run therefore evaluates a single designated test fold rather than a full cross-validation over all folds, following the protocol of EEG-Arena. The validation fold immediately follows the test fold in cyclic order, which yields an approximate training, validation, and test ratio of 60:20:20 at the sample level for WS and at the subject level for CS. Identical partitions are used for all comparison methods within each experimental configuration and random seed.

**Foundation models and hierarchical feature selection.** Four EEG foundation models are evaluated: EEG-JEPA (Li et al., 2026), CBraMod (Wang et al., 2025), LaBraM-Base (Jiang et al., 2024), and REVE-Base (El Ouahidi et al., 2025). They differ in pretraining objective, encoder depth, and feature dimensionality (Table 2). EEG-JEPA serves as the primary backbone for the performance comparison and ablation studies, and the remaining three models are used to assess the applicability of TO-CLARE across pretrained architectures. To accommodate varying encoder depths, hierarchical features are extracted at relative depths. For an encoder with $L$ Transformer blocks, the intermediate-layer index at relative depth $p$ is $\ell_p = \lceil pL \rceil$, and outputs are obtained at 50%, 75%, and 100% depth (the final layer). The final-layer output forms the main-layer feature, and the 50% and 75% outputs serve as auxiliary features for subsequent cross-layer prediction and residual fusion.

Table 2: Foundation models and layer-wise feature extraction settings

| Foundation model | Encoder Layers | Feature dimensionality | Layer at 50% depth | Layer at 75% depth | Final layer |
| --- | --- | --- | --- | --- | --- |
| EEG-JEPA | 12 | 200 | L6 | L9 | L12 |
| CBraMod | 12 | 200 | L6 | L9 | L12 |
| LaBraM-Base | 12 | 200 | L6 | L9 | L12 |
| REVE-Base | 22 | 512 | L11 | L17 | L22 |

**Training and architectural settings.** All experiments are implemented in PyTorch 2.7.1 with CUDA 11.8 on one NVIDIA RTX Pro 6000D GPU. All four foundation models are initialized from pretrained weights. CBraMod, LaBraM-Base, and REVE-Base use the publicly released weights from their official GitHub or Hugging Face repositories, whereas EEG-JEPA, whose pretrained weights are not publicly available, is obtained by Stage-1 self-supervised pretraining on the NMT scalp EEG dataset for 100 epochs using its official open-source implementation, and the resulting encoder is used in all downstream experiments. Downstream adaptation uses the AdamW optimizer with a learning rate of 1e-3, a weight decay of 0.01, a batch size of 16, a maximum of 50 epochs, early stopping with a patience of 10, and three random seeds (0, 99, and 999); the task-oriented representation learning stage is trained for 10 epochs. In the frozen-encoder experiments, the pretrained encoder parameters remain fixed, and only the task projectors (in the first stage only), cross-layer predictors, residual projection layers, dynamic gating modules, and downstream classifiers are updated. Across the four backbones, TO-CLARE adopts identical core architectural hyperparameters, with the dimensions of the adaptation modules matched to the main-layer feature dimension $D$: the task projector uses a $D - 256 - 200$ architecture, and the cross-layer predictor uses a $D - 64 - 200$ bottleneck. A linear residual projection with bias maps the 200-dimensional task-space residuals into the $D$-dimensional feature space. For dynamic gating, the main-layer and projected-residual descriptors are independently layer-normalized, concatenated, and passed through a two-layer $2D - 128 - 1$ MLP. The gating temperature is set to 1.0, and the learnable global residual scaling coefficient $\gamma$ is initialized to 0.05.

**Comparison methods.** Final-layer only serves as the baseline and uses exclusively the final-layer representation. Three conventional hierarchical feature fusion methods are compared. Concat concatenates positionally corresponding tokens from the selected encoder layers along the feature dimension, followed by a learnable linear projection that restores the original feature dimensionality. Sum directly adds positionally aligned tokens with identical feature dimensions and requires no additional feature projection. Attention concatenates the selected layer representations along the token dimension and employs a learnable class (CLS) query to aggregate the resulting sequence through multi-head attention with 4 heads, which produces a single fused token for downstream classification.

**Metrics.** Balanced accuracy (BA) and macro-averaged F1 score (Macro-F1) are used as evaluation metrics. BA is defined as the arithmetic mean of class-wise recall, and Macro-F1 is defined as the arithmetic mean of class-wise F1 scores. Dataset-specific results are reported as the mean ± sample standard deviation (s.d.) over three runs. For aggregate evaluation, dataset-specific scores are first averaged with equal weights within each random seed and evaluation protocol, and the mean and sample s.d. are then computed over runs. The sample s.d. is calculated with a denominator of $R - 1$, where $R = 3$. Absolute performance differences are expressed in percentage points.

## 4.2 Results

The downstream adaptation performance of CLARE and TO-CLARE is first evaluated with the EEG-JEPA encoder frozen. Final-layer only, Concat, Sum, and Attention serve as comparison methods. All methods except Final-layer only use representations extracted from L6, L9, and L12. The experiments are conducted on FACED, BCI-IV-2b, and EEGMat under both the WS and CS evaluation protocols.

Table 3: Aggregate performance of the hierarchical feature fusion methods across the three EEG datasets. Within each random seed and evaluation protocol, dataset-specific metrics are averaged with equal weights. Results are mean ± sample s.d. (%) over three runs. Bold values indicate the highest mean performance in each column.

| Method | WS-BA | CS-BA | WS-Macro-F1 | CS-Macro-F1 |
| --- | --- | --- | --- | --- |
| Final-layer only | 54.06±1.16 | 53.15±1.82 | 53.82±0.56 | 52.51±1.84 |
| Concat | 51.74±1.30 | 52.51±1.56 | 51.52±1.27 | 52.78±1.67 |
| Sum | 55.91±0.54 | 55.34±2.40 | 55.40±0.59 | **55.40±2.33** |
| Attention | 52.85±1.17 | 51.62±0.93 | 52.60±0.98 | 51.09±1.00 |
| CLARE | 56.14±1.71 | 54.93±1.48 | 55.40±1.55 | 54.32±1.45 |
| TO-CLARE | **58.71±0.95** | **55.95±1.72** | **57.75±0.96** | 55.19±1.50 |

**Overall performance.** Table 3 summarizes the mean performance of the feature fusion methods across the three datasets under the WS and CS protocols, and Table 4 reports the dataset-specific results. Compared with Final-layer only, Sum, CLARE, and TO-CLARE improve aggregate decoding performance, whereas Concat and Attention yield no consistent benefit. CLARE achieves a mean BA of 55.54% and a Macro-F1 of 54.86%, which correspond to improvements of 1.93 and 1.69 percentage points over the final-layer baseline, respectively. Although CLARE outperforms Concat and Attention, its aggregate performance remains slightly below that of Sum, which suggests that predictive residual extraction in the original feature space does not necessarily provide more effective auxiliary information than direct feature summation. TO-CLARE further improves the mean BA and Macro-F1 to 57.33% and 56.47%, respectively, exceeding CLARE by 1.79 and 1.61 percentage points. Despite the marginal advantage of Sum in CS Macro-F1, TO-CLARE achieves the highest aggregate performance among the evaluated methods. These results suggest that introducing task-oriented representation learning into cross-layer residual adaptation improves the downstream use of hierarchical features.

Table 4: Dataset-specific results of the hierarchical feature fusion methods with EEG-JEPA. BA and Macro-F1 (%) are mean ± sample s.d. over three runs. All methods except Final-layer only use L6, L9, and L12.

| **Method** | **FACED** | | **BCI-IV-2b** | | **EEGMat** | |
|---|---|---|---|---|---|---|
| | **BA** | **Macro-F1** | **BA** | **Macro-F1** | **BA** | **Macro-F1** |
| **Within-subject (WS)** | | | | | | |
| Final-layer only | 21.19 ± 0.94 | 20.55 ± 1.04 | 72.27±3.17 | 72.22±3.17 | 68.72 ± 1.22 | 68.68 ± 1.47 |
| Concat | 20.90 ± 0.79 | 20.60 ± 0.76 | 73.42 ± 1.36 | 73.34 ± 1.37 | 60.90 ± 4.19 | 60.63 ± 4.67 |
| Sum | 22.34 ± 2.44 | 21.86 ± 2.58 | 73.92 ± 1.35 | 73.91 ± 1.35 | 71.48 ± 3.51 | 70.42 ± 3.83 |
| Attention | 22.35 ± 0.92 | 21.49 ± 1.11 | 71.99 ± 1.57 | 71.94 ± 1.54 | 64.20 ± 1.06 | 64.38 ± 0.51 |
| CLARE | 23.99±0.34 | 23.64 ± 0.26 | 72.50±1.78 | 72.36±1.94 | 71.93±3.75 | 70.22 ± 3.69 |
| TO-CLARE | 27.03±0.92 | 26.77 ± 0.82 | 75.24±1.47 | 75.20±1.50 | 73.87±2.44 | 71.28 ± 1.87 |
| **Cross-subject (CS)** | | | | | | |
| Final-layer only | 18.83 ± 1.93 | 17.94 ± 2.00 | 71.37±3.08 | 70.77±3.24 | 69.25 ± 5.25 | 68.83 ± 3.58 |
| Concat | 20.75 ± 3.64 | 20.37 ± 3.72 | 74.23 ± 4.77 | 74.15 ± 4.72 | 62.54 ± 3.40 | 63.83 ± 4.04 |
| Sum | 21.89 ± 0.72 | 21.81 ± 0.68 | 72.55 ± 2.27 | 71.93 ± 2.78 | 71.57 ± 6.68 | 72.46 ± 5.90 |
| Attention | 19.07 ± 1.34 | 16.84 ± 2.47 | 71.76 ± 1.90 | 70.96 ± 2.20 | 64.03 ± 4.88 | 65.46 ± 5.77 |
| CLARE | 20.51±1.35 | 20.21 ± 1.90 | 73.09±1.43 | 72.78±1.69 | 71.21±4.93 | 69.96 ± 1.90 |
| TO-CLARE | 25.02±0.30 | 24.77 ± 0.25 | 75.25±1.62 | 74.95±1.81 | 67.60±3.47 | 65.86 ± 2.53 |

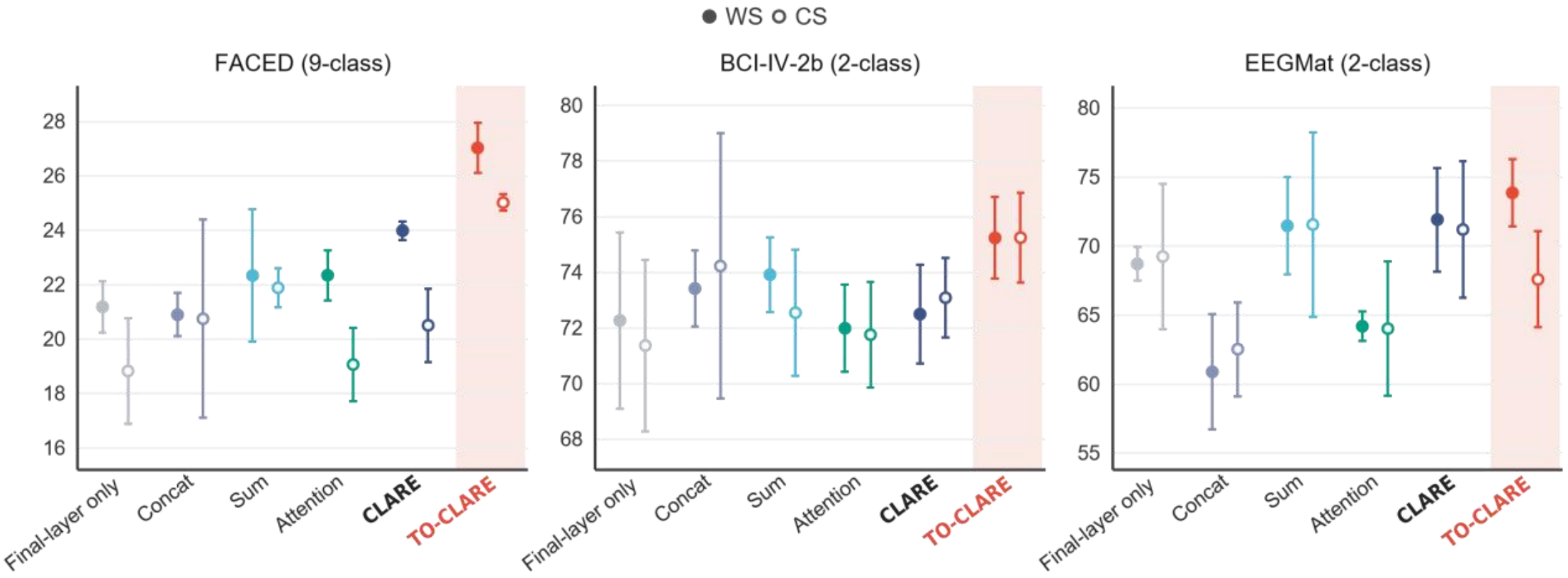

Figure 4: Balanced accuracy of the hierarchical feature fusion methods across the EEG decoding tasks. Performance on FACED, BCI-IV-2b, and EEGMat under the within-subject (WS) and cross-subject (CS) evaluation protocols. Filled and open markers represent WS and CS results, respectively. The y-axes are truncated. Markers and error bars represent the mean and sample s.d. over three runs.

Figure 4 presents the BA of the fusion methods across the three datasets under the WS and CS protocols, and Table 4 lists the corresponding values. TO-CLARE achieves the highest mean BA among the evaluated methods in five of the six dataset – protocol combinations. Relative to CLARE, TO-CLARE improves BA on FACED by 3.04 and 4.51 percentage points under the WS and CS protocols, respectively, and similar gains of 2.74 and 2.16 percentage points are observed on BCI-IV-2b. On EEGMat, TO-CLARE achieves a WS BA of 73.87%, outperforming CLARE by 1.94 percentage points, whereas its CS BA decreases to 67.60% and falls below that of CLARE. These results indicate that the benefit of TO-CLARE extends to different EEG decoding tasks, whereas its adaptation to the data distribution shifts in cross-subject scenarios still requires improvement.

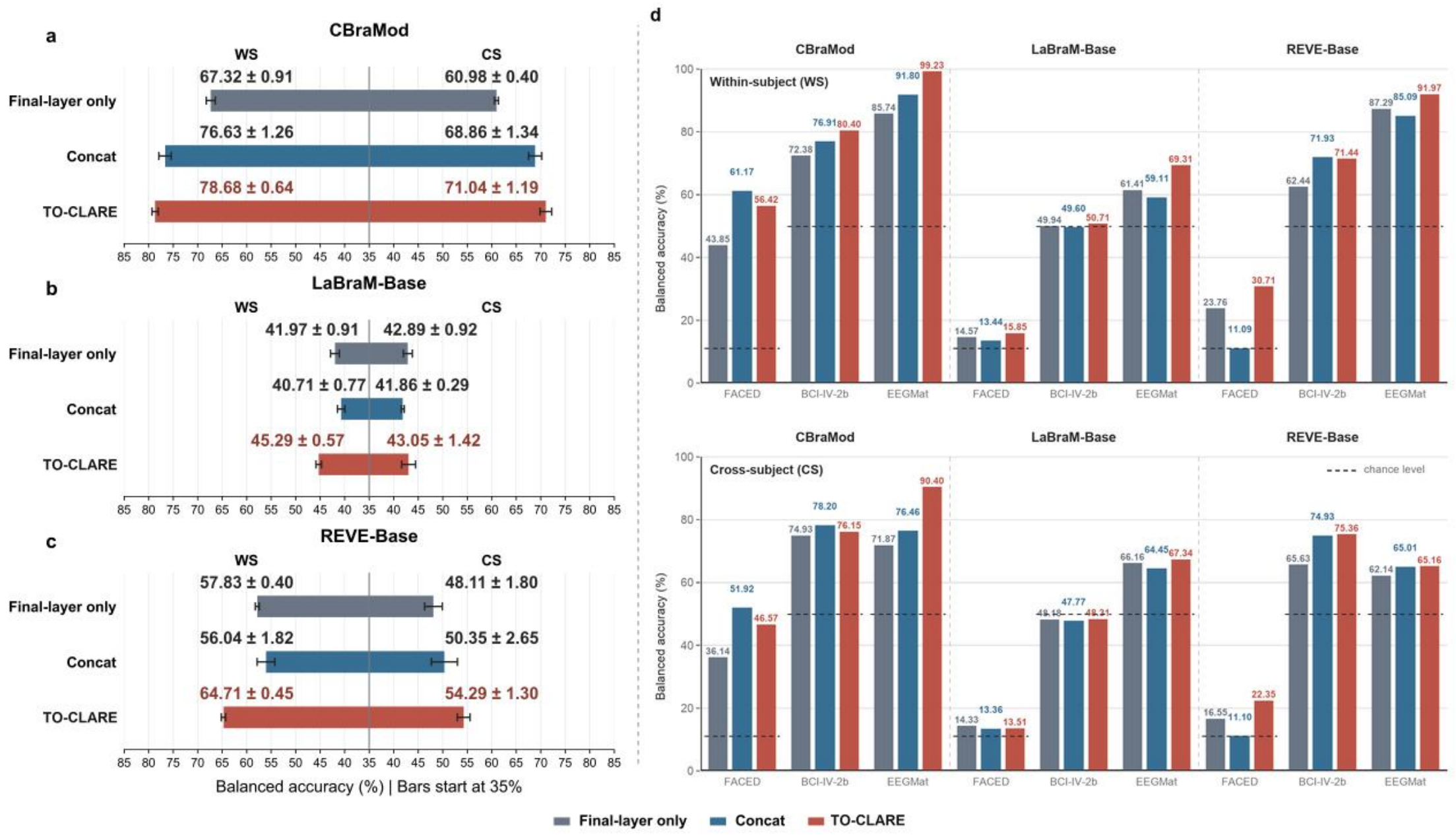

Figure 5: Downstream adaptation performance across EEG foundation models. a – c, Mean BA across the three datasets for CBraMod, LaBraM-Base, and REVE-Base, respectively. Results are mean ± s.d. over three runs. d, Dataset-specific mean BA for the three foundation models under the WS (top) and CS (bottom) protocols. Values are printed above the bars, and dashed segments mark the chance level of each dataset (11.1% for FACED and 50% for BCI-IV-2b and EEGMat).

**Applicability across foundation models.** Figures 5a – c present the aggregate BA of TO-CLARE on CBraMod, LaBraM-Base, and REVE-Base. Relative to Final-layer only, TO-CLARE improves the mean BA by 11.36, 3.32, and 6.88 percentage points under the WS protocol and by 10.06, 0.16, and 6.18 percentage points under the CS protocol, respectively. At the dataset level (Figure 5d), TO-CLARE outperforms the final-layer baseline in 17 of the 18 dataset – protocol settings and achieves the highest BA among the three compared methods (Final-layer only, Concat, and TO-CLARE) in 13 settings. The gains are unevenly distributed across datasets and backbones. With CBraMod, most of the aggregate gain comes from EEGMat (from 85.74% to 99.23% under WS and from 71.87% to 90.40% under CS), whereas Concat outperforms TO-CLARE on FACED (61.17% vs. 56.42% under WS and 51.92% vs. 46.57% under CS) and on BCI-IV-2b under CS (78.20% vs. 76.15%). Concat also exceeds TO-CLARE on BCI-IV-2b with REVE-Base under WS (71.93% vs. 71.44%). With REVE-Base, the BA on FACED improves by 6.95 and 5.80 percentage points under the WS and CS protocols, respectively, whereas the aggregate gain on LaBraM-Base is marginal under the CS protocol (0.16 percentage points). These results indicate that TO-CLARE applies to foundation models with different pretraining objectives, encoder depths, and feature dimensionalities, but that its advantage over simple concatenation depends on the dataset and backbone.

## 4.3 Ablation Studies

Two analyses examine the sources of the improvement with EEG-JEPA. The first compares predictive residuals with full auxiliary-layer features (Figure 6), and the second examines the selection of auxiliary layers (Figure 7). Both follow the main experimental settings unless otherwise stated.

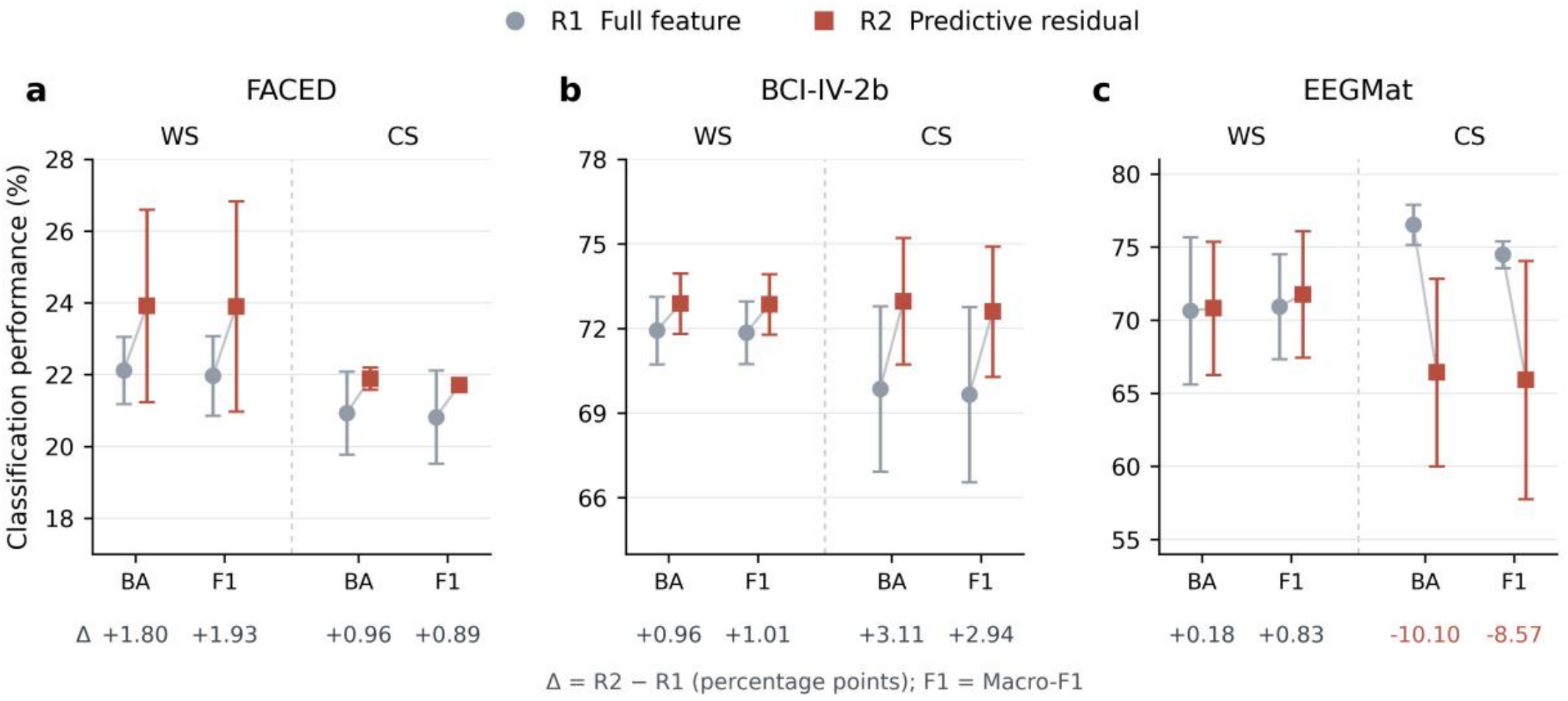

Figure 6: Downstream utility of cross-layer predictive residuals. Comparison of full auxiliary-layer features (R1) and predictive residuals (R2) on FACED (a), BCI-IV-2b (b), and EEGMat (c). BA and Macro-F1 are reported under the WS and CS protocols. Performance differences ($\Delta$) are calculated as R2 minus R1 and expressed in percentage points. Data are mean $\pm$ s.d. over three runs.

**Predictive residuals versus full auxiliary-layer features.** This analysis examines whether the information injected into the main layer should be the full auxiliary-layer feature (R1) or the predictive residual (R2). The comparison is controlled: EEG-JEPA is the backbone, L9 is the only auxiliary layer, L12 is the main layer, and the gating weight is fixed to one so that gating does not influence the comparison. L9 is used instead of a shallower auxiliary layer such as L6 (50% depth) to avoid the additional semantic differences introduced by shallow-layer features, so that the comparison isolates the effect of full features versus residuals at the same fusion point. Predictive residuals achieve higher BA and Macro-F1 in five of the six dataset – protocol combinations (Figure 6). The BA of BCI-IV-2b improves by 0.96 and 3.11 percentage points under the WS and CS protocols, respectively, and that of FACED improves by 1.80 and 0.96 percentage points. The predictive residual removes the component of the auxiliary-layer representation that the main layer can predict, so that the injected information is concentrated in the components complementary to the main layer. Such low-redundancy, complementarity-focused representations are more beneficial for downstream adaptation. The exception is EEGMat under the CS protocol, where BA and Macro-F1 decrease by 10.10 and 8.57 percentage points, respectively, with greater variability across runs. This exception may be related to the between-subject distribution differences introduced by the cross-subject data split.

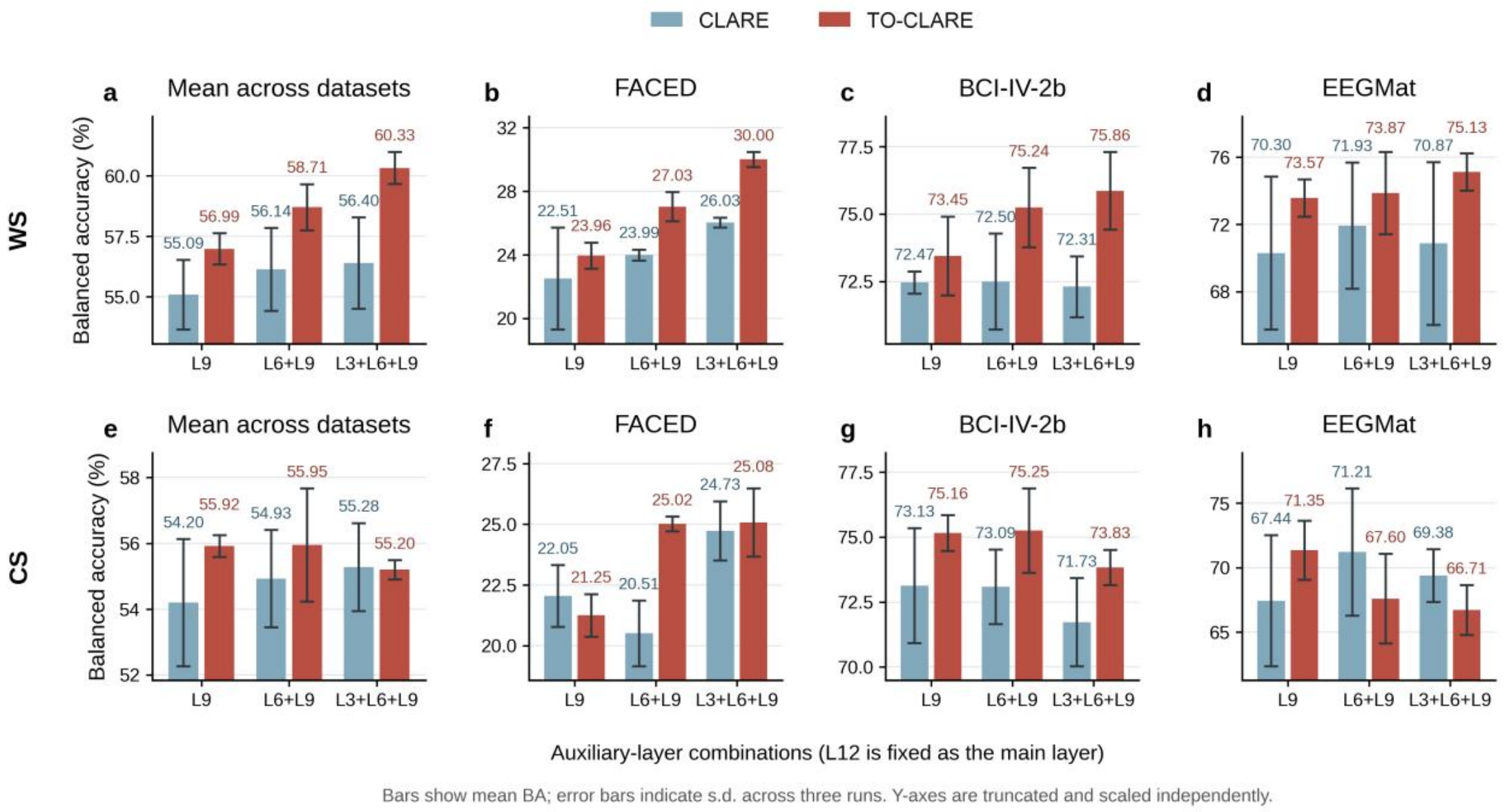

Figure 7: Effect of auxiliary-layer selection on cross-layer residual adaptation. BA of CLARE and TO-CLARE under different auxiliary-layer configurations, with L12 fixed as the main layer. a–d, Within-subject results. e–h, Cross-subject results. Panels a and e show the aggregate performance across datasets, and the remaining panels show dataset-specific results. Bars and error bars represent the mean and sample s.d. over three runs, respectively. The y-axes are truncated and independently scaled.

**Auxiliary-layer selection.** Figure 7 compares CLARE and TO-CLARE across different auxiliary-layer configurations on the EEG-JEPA backbone, with L12 fixed as the main layer. Under the WS protocol, increasing the number of fused layers from two to four raises the mean BA of TO-CLARE from 56.99% to 60.33% and that of CLARE from 55.09% to 56.40%, and the gap between the two methods widens from 1.90 to 3.93 percentage points. TO-CLARE outperforms CLARE under all WS layer configurations and achieves the highest WS BA on each dataset with four-layer fusion; on FACED, extending TO-CLARE from two-layer to four-layer fusion increases BA by 6.04 percentage points. These results indicate that introducing additional auxiliary layers consistently improves performance under the WS protocol. Under the CS protocol, the performance trends vary across datasets as the auxiliary-layer configuration changes. Performance on FACED improves with an increasing number of fused layers, whereas no consistent improvement is observed on the smaller cross-subject datasets BCI-IV-2b and EEGMat. Nevertheless, the mean BA of TO-CLARE remains within a narrow range of 55.20% – 55.95%, which indicates that its performance is insensitive to the auxiliary-layer configuration and remains stable under cross-subject conditions. These observations suggest that the adaptation performance of TO-CLARE in cross-subject small-sample settings is constrained by the sample size and inter-subject distribution differences, and further improvement is needed.

# 5 Discussion

## 5.1 Principal Findings

This study proposes CLARE and TO-CLARE for the downstream adaptation of EEG foundation models and evaluates them on three EEG decoding tasks and four foundation models. Three findings emerge. First, with the EEG-JEPA encoder frozen, TO-CLARE achieves the highest aggregate performance among the evaluated methods, with a mean BA of 57.33% across the three datasets and two protocols, which exceeds CLARE by 1.79 percentage points and the conventional fusion methods by 1.70 – 5.21 percentage points. Second, predictive residuals are more useful than full auxiliary-layer features in five of the six dataset – protocol combinations, and additional auxiliary layers improve within-subject performance. Third, the gains transfer to CBraMod, LaBraM-Base, and REVE-Base, where TO-CLARE improves over the final-layer baseline in 17 of 18 dataset – protocol settings, but they are unevenly distributed: simple concatenation outperforms TO-CLARE in four settings, most clearly on FACED with CBraMod.

## 5.2 Relation to Existing Adaptation Strategies

Existing adaptation strategies for EEG foundation models mainly operate on pretrained parameters or on complete features. Parameter-oriented approaches, such as full-parameter fine-tuning and LoRA-based adaptation (Lee et al., 2025), update the pretrained weights. Feature-oriented approaches, such as classifier-head training on frozen encoders (Liu et al., 2026), graph adapters (Suzumura et al., 2024), and prompt learning (Choi et al., 2026), depend on the final-layer representation. Conventional hierarchical fusion, including concatenation, summation, and attention (Hu et al., 2024; Huang et al., 2024), aggregates complete intermediate-layer features, and layer-wise distillation transfers these features to a student model (Wang et al., 2026). TO-CLARE differs from these strategies in that it treats the intermediate layers as a source of supplementary information rather than as features to be fused or distilled: only the component that the main layer cannot predict is injected. By construction (Eq. (12)), the fused representation reduces to the main-layer representation when the gating weights or the scaling coefficient approach zero, which keeps the final-layer pathway intact. Because TO-CLARE does not modify the pretrained encoder, it can also be combined with parameter-efficient fine-tuning.

The dataset-level results in Figure 5d qualify this picture. Concatenation gives the classifier direct access to complete intermediate-layer features, which is advantageous when those features are highly informative for the task: on FACED with CBraMod, Concat exceeds TO-CLARE by 4.75 and 5.35 percentage points under the WS and CS protocols. The same access also exposes the classifier to noisy or misaligned features. Concat stays at the chance level on FACED with REVE-Base (11.09% and 11.10%) and remains below the final-layer baseline in all six settings with LaBraM-Base. TO-CLARE instead injects only the residual that the main layer cannot predict, scaled by a learnable coefficient and a gating weight, which limits both the benefit and the risk. Consistent with this interpretation, TO-CLARE improves over the final-layer baseline in 17 of the 18 settings, and its largest gains occur on EEGMat (for example, from 85.74% to 99.23% with CBraMod under WS, compared with 91.80% for Concat). Which behavior dominates depends on the backbone and dataset, and the present results do not identify in advance the conditions under which full features should be preferred over residuals.

## 5.3 Why Task-Oriented Predictive Residuals Help

Two observations explain why task-oriented residuals improve decoding. The first concerns what the residual contains. The residual is the part of the auxiliary-layer representation that a bottleneck predictor cannot reproduce from the main layer. In the original feature space, this part also contains components that are unpredictable but task-irrelevant, such as noise and subject-specific patterns, which may explain why CLARE does not consistently outperform simple summation (Table 3). Constructing the residual in a task space supervised by the downstream labels increases the proportion of task-relevant components and improves the aggregate BA by 1.79 percentage points over CLARE. The second concerns where complementary information resides. EEG-JEPA organizes information differently across encoder depth: basic signal statistics remain accessible in shallow layers, whereas within-signal interactions and cross-channel relations become more accessible in deeper layers (Li et al., 2026). Intermediate layers therefore provide representations that differ from the final layer, and Figure 7 shows that the benefit of additional auxiliary layers is larger for TO-CLARE than for CLARE. These observations are consistent with the view that task-oriented cross-layer prediction extracts complementary information distributed across depths rather than merely adding more features.

## 5.4 Practical Implications

TO-CLARE has three characteristics that suit EEG applications with limited labeled data. **First**, it is plug-and-play: the framework attaches to the intermediate layers of a frozen encoder, requires no change to the pretrained architecture, and uses the same configuration for foundation models with different depths and feature dimensionalities (Table 2). **Second**, its adaptation modules consist of small MLPs and sample-wise scalar gates (Section 4.1), which keeps the number of additional parameters small relative to the frozen encoder. With EEG-JEPA ($D = 200$), TO-CLARE adds 446,773 parameters, about 9.1% of the 4.92M-parameter encoder. Of these, the task projectors and auxiliary classification heads (210,130 parameters) are frozen after the task-oriented representation learning stage, leaving 345,333 trainable parameters (with 108,690 parameters belong to classification heads) in the main classification stage, and the training time per epoch is 1.17 times that of the final-layer baseline. This overhead is, however, the largest among the compared fusion strategies: Concatenation adds 120,200 parameters, Attention adds 201,600 in total (120,199 of which are used in the forward pass), and Sum adds none. Therefore, although TO-CLARE is effective across the three datasets and four foundation models, reducing its adaptation parameters, for example by sharing the predictors or task projectors across auxiliary layers or by using low-rank residual projections, remains an important direction for lightweight deployment. **Third**, it is task-aware: task supervision is introduced before residual extraction, so that the same pretrained encoder can be adapted to different tasks without fine-tuning. These features suggest that TO-CLARE can serve as a general downstream-adaptation component for EEG foundation models in emotion recognition, motor imagery, and cognitive state assessment.

Table 5: Adaptation overhead with EEG-JEPA ($D = 200$). Additional parameters and relative time are reported with respect to the final-layer-only baseline.

| Method | Additional parameters | Trainable parameters in the main stage (incl. classification head) | Time per epoch | Relative time | Additional warm-up |
| --- | --- | --- | --- | --- | --- |
| Original | 0 | 108,690 | 0.712 min | 1.00× | no |
| Concat | 120,200 | 228,890 | 0.731 min | 1.03× | no |
| Sum | 0 | 108,690 | 0.718 min | 1.01× | no |
| Attention | 201,600 | 228,889 | 0.816 min | 1.15× | no |
| TO-CLCRA | 446,773 | 345,333（task projector / auxiliary heads 210,130 frozen after warm-up） | 0.829 min | 1.17× | task warm-up 10 epoch + predictor warm-up 10 epoch |

## 5.5 Limitations and Future Work

This study has several limitations. First, the evaluation covers three datasets with at most 123 participants, and the cross-subject splits of BCI-IV-2b and EEGMat include only nine and 36 participants, respectively. FACED is also close to the chance level for several backbone – protocol combinations: with LaBraM-Base, all methods remain between 13% and 16% (chance level 11.1%) under both protocols, and with REVE-Base, the CS results on FACED range from the chance level to 22.4%. Differences among methods in these settings are therefore small in absolute terms and should not be over-interpreted, although they are included in the counts reported in Section 4.2. Second, each run evaluates a single designated test fold rather than a full cross-validation over all folds, following the benchmark protocol, which increases the variance of the estimates. Third, under the WS protocol, EEG segments are randomly shuffled before splitting, so that temporally adjacent segments from the same recording may appear in the training and test sets. The WS results should therefore be read as an upper bound obtained under a common benchmark protocol, and trial-wise splitting is a natural extension. The CS protocol is not affected by this issue, but its results, particularly the decrease of TO-CLARE relative to CLARE on EEGMat, should be interpreted with caution. Fourth, the residual is defined with respect to a bottleneck predictor, and it inevitably contains approximation error and task-irrelevant components in addition to complementary information; the framework does not explicitly separate these components. Fifth, the auxiliary layers are selected at fixed relative depths (50% and 75%), whereas Figure 7 suggests that the optimal layer configuration depends on the dataset and protocol. Sixth, only classification tasks are considered, and the framework has not been examined with an unfrozen encoder or with other paradigms such as regression. Finally, the comparison methods are limited to final-layer features and conventional fusion approaches; a direct comparison with full-parameter fine-tuning, parameter-efficient fine-tuning such as LoRA-based adaptation (Lee et al., 2025), and recent adaptation methods under the same protocol is lacking. Future work will address these points, improve the cross-subject robustness of the residual representations, investigate task-dependent auxiliary-layer selection, extend predictive residual learning to multimodal feature fusion, and combine TO-CLARE with parameter-efficient fine-tuning.

# 6 Conclusion

This study presents CLARE and its task-oriented extension, TO-CLARE, to improve the use of hierarchical representations in EEG foundation models. CLARE reformulates direct hierarchical feature fusion as the extraction and adaptive injection of cross-layer predictive residuals, whereas TO-CLARE incorporates auxiliary classification supervision to construct residuals in task-supervised representation spaces. With the EEG-JEPA encoder frozen, TO-CLARE achieves a mean BA of 57.33% across three datasets and two protocols, higher than CLARE and the conventional fusion methods in aggregate, and the residual and layer-selection analyses support the utility of predictive residual adaptation. The gains also transfer to CBraMod, LaBraM-Base, and REVE-Base in most settings, although simple concatenation remains stronger on FACED with CBraMod and the cross-subject results are less consistent.

Looking ahead, TO-CLARE will be integrated into TENDRIL, an brain foundation model currently being developed in our group that is designed to learn stronger and more transferable brain representations. Because the framework is independent of the pretraining objective and leaves the pretrained encoder unchanged, it will serve as a modular, plug-and-play interface for hierarchical feature adaptation in TENDRIL. We expect that the combination of stronger backbone representations and task-oriented residual learning will bring further gains, and a systematic evaluation will be reported in future work. More immediate work will focus on improving the cross-subject robustness of the residual representations, investigating task-dependent auxiliary-layer selection, and extending predictive residual learning to multimodal feature fusion.

# Data availability

The three downstream datasets are publicly available: FACED (Chen et al., 2023), BCI Competition IV 2b (Leeb et al., 2007), and EEGMat (Zyma et al., 2019). The data partitioning and evaluation protocols follow EEG-Arena (Z. Chen et al., 2026). The pretrained weights of CBraMod, LaBraM-Base, and REVE-Base are publicly released by their authors.